\documentclass[letterpaper, 10 pt, conference]{ieeeconf}  % Comment this line out if you need a4paper

\IEEEoverridecommandlockouts                              % This command is only needed if 
\usepackage{cite}
\usepackage{amsmath,amssymb,amsfonts}
\usepackage{graphicx}
\usepackage{textcomp}
\usepackage{siunitx}
\usepackage{xcolor}
\usepackage{hyperref}
\usepackage{diagbox}
\usepackage{algorithm}
\usepackage{algpseudocode}
\usepackage{subcaption}
\usepackage{tabularx}
\usepackage{booktabs}
\usepackage{makecell}
\usepackage{tikz}

\usetikzlibrary{positioning, arrows.meta, shapes.geometric, calc, fit, backgrounds}
\AtBeginDocument{%
  \setlength{\textfloatsep}{1.05\baselineskip plus 0.2\baselineskip minus 0.4\baselineskip}%
  \setlength{\dbltextfloatsep}{1.05\baselineskip plus 0.2\baselineskip minus 0.4\baselineskip}%
  \setlength{\floatsep}{0.8\baselineskip plus 0.2\baselineskip minus 0.2\baselineskip}%
  \setlength{\dblfloatsep}{0.8\baselineskip plus 0.2\baselineskip minus 0.2\baselineskip}%
  \setlength{\intextsep}{0.8\baselineskip plus 0.2\baselineskip minus 0.2\baselineskip}%
}

\usetikzlibrary{arrows.meta, positioning, calc, fit, backgrounds}
 
\definecolor{lstmFill}{HTML}{EBE9FB}
\definecolor{lstmStroke}{HTML}{5B4FC2}
\definecolor{lstmText}{HTML}{312380}
 
\definecolor{robotFill}{HTML}{F1EEE6}
\definecolor{robotStroke}{HTML}{5C5A55}
\definecolor{robotText}{HTML}{2C2C2A}
 
\definecolor{adaptFill}{HTML}{F8E6DF}
\definecolor{adaptStroke}{HTML}{A8401E}
\definecolor{adaptText}{HTML}{6E2911}
 
\definecolor{pcFill}{HTML}{E3EDF7}
\definecolor{pcStroke}{HTML}{1E5FAC}
\definecolor{pcText}{HTML}{0C3D70}
 
\definecolor{fbU}{HTML}{14488A}      % "past u" dashed
\definecolor{fbZ}{HTML}{0D6648}      % "past z" dashed
\definecolor{gray60}{HTML}{6B6B6B}
\definecolor{gray80}{HTML}{4A4A4A}
 
\tikzset{
  >={Stealth[length=1.8mm, width=1.6mm]},
  every node/.append style={font=\small, inner sep=2pt},
  blk/.style    ={rectangle, rounded corners=2pt, line width=0.55pt,
                  minimum width=17mm, minimum height=8.5mm, align=center},
  lstm/.style   ={blk, fill=lstmFill,  draw=lstmStroke,  text=lstmText},
  robot/.style  ={blk, fill=robotFill, draw=robotStroke, text=robotText,
                  minimum width=10mm},
  adapt/.style  ={blk, fill=adaptFill, draw=adaptStroke, text=adaptText,
                  minimum width=22mm, minimum height=10mm},
  pcblk/.style  ={blk, fill=pcFill,    draw=pcStroke,    text=pcText,
                  minimum width=42mm,  minimum height=10mm},
  sum/.style    ={circle, draw, line width=0.5pt, inner sep=0pt,
                  minimum size=3.2mm, font=\tiny},
  arr/.style    ={->, line width=0.55pt},
  fb/.style     ={->, line width=0.55pt, dashed,
                  dash pattern=on 1.4pt off 1pt},
  numbadge/.style={circle, fill=adaptStroke, text=white,
                   inner sep=0pt, minimum size=3.4mm,
                   font=\scriptsize\bfseries},
  var/.style    ={font=\bfseries\itshape\small},
  glab/.style   ={font=\scriptsize\bfseries\itshape, text=gray80},
  panel/.style  ={font=\bfseries\normalsize, anchor=south west},
  ptitle/.style ={font=\bfseries\normalsize, text=gray80, anchor=south},
  psub/.style   ={font=\scriptsize\itshape, text=gray60, anchor=south},
}

\usepackage[T1]{fontenc}
\newif\ifshowrevisions
\showrevisionsfalse
\newcommand{\revised}[1]{\ifshowrevisions\textcolor{blue!65!black}{#1}\else#1\fi}
\title{\LARGE \bf
Online Predictive Coding for Adaptive Shape Control of Soft Robots*
}

\author{Baljinder Singh Bal$^{1,2}$, Muhammad Sunny Nazeer$^{2}$, Alexandre Pitti$^{1}$, Laura Cohen$^{1}$, \\ Lola Ca\~namero$^{1}$ and Cecilia Laschi$^{2}$ % stps a space
\thanks{*This work was supported by an IPAL CYU-NUS scholarship.}% <-this % stops a space
\thanks{Code and data are available at \url{https://github.com/singhbal-baljinder/pc-rnn-control}.}%
\thanks{$^{1}$B. S. Bal, A. Pitti, L. Cohen and L. Ca\~namero are with the ETIS Laboratory UMR 8051, CY Cergy Paris University, ENSEA, CNRS, Cergy, France.
        {\tt\small baljinder.singh-bal@cyu.fr}}%
\thanks{$^{2}$B. S. Bal, M. S. Nazeer and C. Laschi are with the Department of Mechanical Engineering, National University of Singapore, Singapore.}%
}

\begin{document}

\maketitle
\thispagestyle{empty}
\pagestyle{empty}

\begin{abstract}
Soft robots are well suited to tasks requiring adaptability and safe interaction, but their compliance introduces nonlinear effects that make modeling difficult. Therefore, they are typically controlled with data-driven methods trained offline on fixed data. Prior work has proposed online learning mechanisms to improve controllers without retraining the policy. Inspired by theories of adaptive behavior in biological systems, where prediction-error minimization can be cast as a free-energy-minimizing process, we propose the Predictive Coding Recurrent Neural Network with known Inputs (PC-RNN-I), a bio-inspired online learner that refines its predictions through repeated inference steps and precision learning. We demonstrate it on shape control with a cable-driven soft arm, showing that naively closing the loop around a learned \emph{recurrent} policy degrades tracking below the open-loop policy itself, a failure not observed for the feedforward policies previously corrected this way, whereas an adaptive reference correction driven by online learners recovers and improves it \revised{without an additional offline training dataset}. Furthermore, we benchmark recurrent and non-parametric online learners as adaptive forward models in open- and closed-loop tasks, including temporary faults. Our method achieves the lowest tracking error, thanks to its low prediction error and variance.
\end{abstract}

% ----------------------------------------------------------------------------
\section{INTRODUCTION}
Soft robots offer an interesting opportunity for highly interactive tasks that require direct physical contact, such as in healthcare applications \cite{Raman2024}. Their compliant bodies are often designed to mimic the adaptability observed in biological systems, but that flexibility makes them harder to model and control than rigid robots, particularly when interacting with the external environment \cite{Mengaldo2022}. Several data-driven methods have been proposed to deploy
such systems in real-world scenarios and generate complex adaptive behaviors
\cite{Laschi2023}\cite{Falotico2024}. Often such methods rely on offline batch learning that assumes minimal change in the environment and robot body during learning and execution. Such variations are to be expected under external perturbations, or when tasks run under conditions unlike those seen in training.

Among the many solutions, a popular choice is to deploy models that can be
executed and updated online using new observations coming from the robot
sensors, adapting the model without having to relearn the control policy
\cite{Nguyen-Tuong2011}\cite{SIGAUD20111115}. Crucially, however, prior online-learning work on soft robots has mostly relied on a narrow set of methods, often non-parametric ones such as Gaussian-process-based models \cite{Tang2020}\cite{Nazeer2024}. Importantly, for \emph{feedforward} multilayer perceptron (MLP) policies, prior work reports improved tracking with both simple feedback and online reference correction, compared to open-loop strategies \cite{Kalidindi2019}. As we will show, Recurrent Neural Networks are a competitive parametric alternative. However, we show that contrary to prior work \cite{Kalidindi2019}, the same naive feedback drives a recurrent policy \emph{below} its own open-loop tracking, and only a corrected reference recovers it. Such forward models are moreover typically selected on open-loop mean prediction error, a criterion never validated against closed-loop tracking \cite{Owen2020}.

% =====================================================================
%  Figure 1 - PC-RNN-I paper.  Single row, footprint <= the original.
%  Requires: \usepackage{tikz} with libraries arrows.meta, calc, positioning
% =====================================================================

\definecolor{lstmFill}{HTML}{EBE9FB}
\definecolor{lstmStroke}{HTML}{5B4FC2}
\definecolor{lstmText}{HTML}{312380}
\definecolor{robotFill}{HTML}{F1EEE6}
\definecolor{robotStroke}{HTML}{5C5A55}
\definecolor{robotText}{HTML}{2C2C2A}
\definecolor{adaptFill}{HTML}{F8E6DF}
\definecolor{adaptStroke}{HTML}{A8401E}
\definecolor{adaptText}{HTML}{6E2911}
\definecolor{pcFill}{HTML}{E3EDF7}
\definecolor{pcStroke}{HTML}{1E5FAC}
\definecolor{pcText}{HTML}{0C3D70}
\definecolor{bandFill}{HTML}{F6F5F1}
\definecolor{bandStroke}{HTML}{CFCCC3}
\definecolor{olcFill}{HTML}{E7F2EC}
\definecolor{olcStroke}{HTML}{1F7A55}
\definecolor{olcText}{HTML}{14503A}
\definecolor{gray60}{HTML}{6B6B6B}
\definecolor{gray80}{HTML}{4A4A4A}

% Shared core: (a) and (b) are identical above the band by construction.
\newcommand{\PanelCore}[1]{%
	\node[lstm] (#1pol) at (3.42,0)
	{Inverse model\\[-2pt]
		\textcolor{lstmStroke}{\large LSTM, fixed}\\[-3pt]
		\textcolor{lstmStroke}{\large $f_{control}$ (Eq.~\ref{eq:policy})}};
	\node[robot] (#1arm) at (6.25,0) {Robot};
	\draw[arr] (#1pol.east) -- (#1arm.west);
	\node[reg, minimum width=2.85cm, minimum height=0.48cm] (#1ureg) at (3.42,1.60) {};
	\draw[regline] ($(#1ureg.north)+(-0.475,0)$) -- ($(#1ureg.south)+(-0.475,0)$);
	\draw[regline] ($(#1ureg.north)+( 0.475,0)$) -- ($(#1ureg.south)+( 0.475,0)$);
	\node[cell] at ($(#1ureg.center)+(-0.95,0)$) {$k\!-\!1$};
	\node[cell] at  (#1ureg.center)              {$k\!-\!2$};
	\node[cell] at ($(#1ureg.center)+( 0.95,0)$) {$k\!-\!3$};
	\draw[arr] (#1arm.north) |- (#1ureg.east);
	\draw[arr] (#1ureg.south) -- (#1pol.north);
	\node[slab, anchor=east] at (1.89,1.60) {$u^{m}$};
}

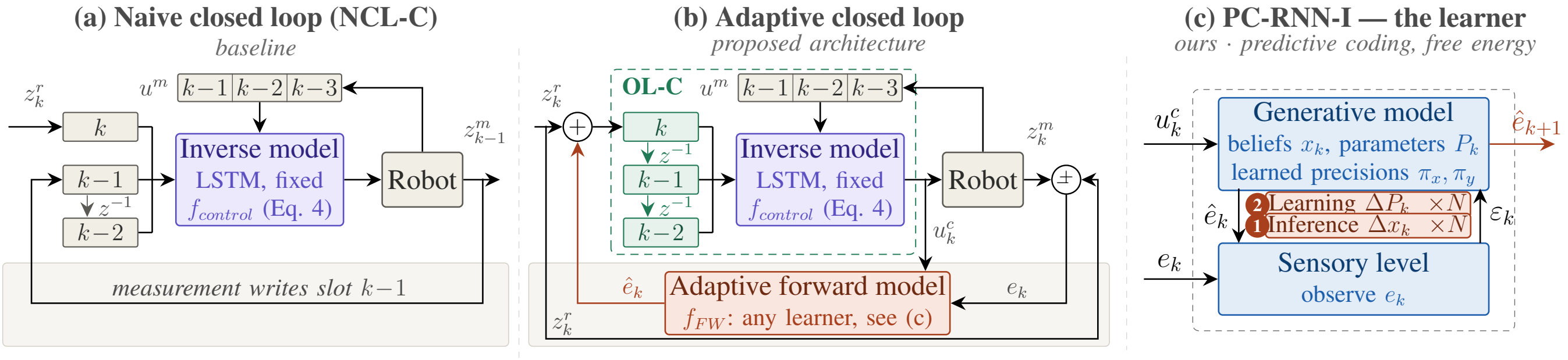
\begin{figure*}[!t]
	\centering
	\resizebox{\textwidth}{!}{%
		\begin{tikzpicture}
			\tikzset{
				>={Stealth[length=2.6mm, width=2.4mm]},
				every node/.append style={font=\Large, inner sep=2pt},
				blk/.style     ={rectangle, rounded corners=2pt, line width=0.75pt, align=center},
				lstm/.style    ={blk, fill=lstmFill,  draw=lstmStroke,  text=lstmText,
					minimum width=27mm, minimum height=16mm},
				robot/.style   ={blk, fill=robotFill, draw=robotStroke, text=robotText,
					minimum width=14mm, minimum height=9.5mm},
				adapt/.style   ={blk, fill=adaptFill, draw=adaptStroke, text=adaptText},
				pcblk/.style   ={blk, fill=pcFill,    draw=pcStroke,    text=pcText},
				reg/.style     ={rectangle, rounded corners=1pt, line width=0.6pt,
					fill=robotFill, draw=robotStroke, text=robotText},
				regc/.style    ={rectangle, rounded corners=1pt, line width=0.6pt,
					fill=olcFill, draw=olcStroke, text=olcText},
				regline/.style ={line width=0.4pt, draw=robotStroke},
				regcline/.style={line width=0.4pt, draw=olcStroke},
				cell/.style    ={font=\large, text=robotText, inner sep=1pt},
				cellc/.style   ={font=\large, text=olcText, inner sep=1pt},
				band/.style    ={fill=bandFill, draw=bandStroke, line width=0.4pt,
					rounded corners=2pt},
				sum/.style     ={circle, draw, line width=0.7pt, inner sep=0pt,
					minimum size=5.0mm, font=\large},
				arr/.style     ={->, line width=0.75pt},
				pred/.style    ={->, line width=0.75pt, draw=adaptStroke},
				shiftarr/.style ={->, line width=0.5pt, draw=robotStroke},
				olc/.style     ={draw=olcStroke, line width=0.55pt, rounded corners=3pt,
					dash pattern=on 1.4mm off 1.0mm, fill=none},
				shiftarrc/.style={->, line width=0.5pt, draw=olcStroke},
				slabo/.style   ={font=\large\itshape, text=olcStroke, inner sep=1.2pt},
				slab/.style    ={font=\large\itshape, text=gray80, inner sep=1.2pt},
				slabr/.style   ={font=\large\itshape, text=adaptStroke, inner sep=1.2pt},
				var/.style     ={font=\Large\bfseries\itshape},
				ptitle/.style  ={font=\Large\bfseries, text=gray80, align=center},
				psub/.style    ={font=\large\itshape, text=gray60, align=center},
			}
			
			\coordinate (ytit) at (0,2.50);
			
			% ================= (a) =================
			\begin{scope}[local bounding box=panelA]
				\draw[band] (-1.05,-1.45) rectangle (7.75,-2.90);
				\PanelCore{A}
				% --- configuration window: three slots, only k and k-1 are chained ---
				\node[reg, minimum width=1.30cm, minimum height=0.50cm] (Ak1) at (0.65, 0.92) {};
				\node[cell] at (Ak1.center) {$k$};
				\node[reg, minimum width=1.30cm, minimum height=0.50cm] (Ak0) at (0.65, 0.00) {};
				\node[cell] at (Ak0.center) {$k\!-\!1$};
				\node[reg, minimum width=1.30cm, minimum height=0.50cm] (Akm) at (0.65,-0.92) {};
				\node[cell] at (Akm.center) {$k\!-\!2$};
				% single shift, inside the measurement chain only
				\draw[shiftarr] (0.42,-0.27) -- (0.42,-0.65);
				\node[slab, anchor=west] at (0.56,-0.46) {$z^{-1}$};
				% write ports
				\draw[arr] (-0.95,0.92) -- (Ak1.west);
				\node[slab, anchor=south] at (-0.50,1.22) {$z^{r}_{k}$};
				% window bus into the policy
				\draw[line width=0.75pt] (Ak1.east) -- (1.55,0.92) (Akm.east) -- (1.55,-0.92)
				(1.55,0.92) -- (1.55,-0.92);
				\draw[arr] (Ak0.east) -- (Apol.west|-Ak0);
				
				\draw[arr] (Aarm.east) -- (7.60,0);
				\node[slab, anchor=south] at (7.34,0.56) {$z^{m}_{k-1}$};
				\coordinate (Atap) at (7.30,0);
				\fill (Atap) circle (0.55pt);
				\draw[arr] (Atap) -- (7.30,-2.15) -- (-0.55,-2.15) -- (-0.55,0.00) -- (Ak0.west);
				\node[slab, anchor=south] at (3.42,-2.10) {measurement writes slot $k\!-\!1$};
			\end{scope}
			
			% ================= (b) =================
			\begin{scope}[local bounding box=panelB, shift={(9.75,0)}]
				\draw[band] (-1.65,-1.45) rectangle (8.45,-2.90);
				% --- the open-loop controller: (b) adds only the correction to it ------
				\draw[olc] (-0.22,-1.30) rectangle (5.08,1.92);
				\node[font=\large\bfseries, text=olcStroke, anchor=north west]
				at (-0.10,1.86) {OL-C};
				\PanelCore{B}
				
				\node[sum] (Bsum) at (-0.80,0.92) {};
				\node[font=\large] at (Bsum.center) {$+$};
				\node[sum] (Bdif) at (7.70,0) {};
				\node[font=\small] at ($(Bdif.center)+(0,0.05)$) {$+$};
				\node[font=\small] at ($(Bdif.center)+(-0.06,-0.05)$) {$-$};
				
				% --- one chain: written at k+1, shifted down twice ---
				\node[regc, minimum width=1.30cm, minimum height=0.50cm] (Bk1) at (0.65, 0.92) {};
				\node[cellc] at (Bk1.center) {$k$};
				\node[regc, minimum width=1.30cm, minimum height=0.50cm] (Bk0) at (0.65, 0.00) {};
				\node[cellc] at (Bk0.center) {$k\!-\!1$};
				\node[regc, minimum width=1.30cm, minimum height=0.50cm] (Bkm) at (0.65,-0.92) {};
				\node[cellc] at (Bkm.center) {$k\!-\!2$};
				\draw[shiftarrc] (0.42, 0.65) -- (0.42, 0.27);
				\node[slabo, anchor=west] at (0.56, 0.46) {$z^{-1}$};
				\draw[shiftarrc] (0.42,-0.27) -- (0.42,-0.65);
				\node[slabo, anchor=west] at (0.56,-0.46) {$z^{-1}$};
				
				\draw[arr] (-1.55,0.92) -- (Bsum.west);
				\node[slab, anchor=south] at (-1.25,1.22) {$z^{r}_{k}$};
				\coordinate (Bref) at (-1.35,0.92);
				\fill (Bref) circle (0.55pt);
				\draw[arr] (Bsum.east) -- (Bk1.west);
				\draw[line width=0.75pt] (Bk1.east) -- (1.55,0.92) (Bkm.east) -- (1.55,-0.92)
				(1.55,0.92) -- (1.55,-0.92);
				\draw[arr] (Bk0.east) -- (Bpol.west|-Bk0);
				
				\draw[arr] (Barm.east) -- (Bdif.west);
				\node[slab, anchor=south] at (7.25,0.56) {$z^{m}_{k}$};
				
				\node[adapt, minimum width=3.90cm, minimum height=1.05cm] (BFW) at (3.20,-2.15)
				{Adaptive forward model\\[-2pt]
					\textcolor{adaptStroke}{\large $f_{FW}$: any learner, see (c)}};
				
				\coordinate (Buc) at (5.25,0);
				\fill (Buc) circle (0.55pt);
				\draw[arr] (Buc) -- (Buc|-BFW.north);
				\node[slab, anchor=west] at (5.33,-0.92) {$u^{c}_{k}$};
				
				\draw[arr] (Bdif.south) -- (7.70,-2.15) -- (BFW.east);
				\node[slab, anchor=south] at (6.85,-2.10) {$e_{k}$};
				
				\draw[pred] (BFW.west) -- (-0.80,-2.15) -- (Bsum.south);
				\node[slabr, anchor=south east] at (0.40,-2.10) {$\hat{e}_{k}$};
				
				\draw[arr] (Bref) -- (-1.35,-2.77) -- (8.25,-2.77) -- (8.25,0) -- (Bdif.east);
				\node[slab, anchor=south west] at (-1.30,-2.75) {$z^{r}_{k}$};
			\end{scope}
			
			% ================= (c) =================
			\begin{scope}[local bounding box=panelC, shift={(20.10,-0.53)}]
				\node[rectangle, rounded corners=3pt, draw=gray60, line width=0.4pt,
				dash pattern=on 1.1mm off 0.9mm, fill=none,
				minimum width=5.60cm, minimum height=4.20cm] (Ccont) at (2.35,0) {};
				
				\node[pcblk, minimum width=4.70cm, minimum height=1.55cm] (Cgen) at (2.35, 1.15)
				{Generative model\\[-2pt]
					\textcolor{pcStroke}{\large beliefs $x_k$, parameters $P_k$}\\[-3pt]
					\textcolor{pcStroke}{\large learned precisions $\pi_x,\pi_y$}};
				\node[pcblk, minimum width=4.70cm, minimum height=1.25cm] (Csen) at (2.35,-1.20)
				{Sensory level\\[-2pt]\textcolor{pcStroke}{\large observe $e_k$}};
				
				\draw[arr] (0.35,0.375) -- (0.35,-0.575);
				\node[var, anchor=east] at (0.26,-0.10) {$\hat{e}_k$};
				\draw[arr] (4.55,-0.575) -- (4.55,0.375);
				\node[var, anchor=west] at (4.64,-0.10) {$\varepsilon_k$};
				
				\node[adapt, minimum width=3.56cm, minimum height=0.38cm, inner sep=1pt,
				font=\large] (Clearn) at (2.60, 0.09) {Learning $\Delta P_k$ \ $\times N$};
				\node[adapt, minimum width=3.56cm, minimum height=0.38cm, inner sep=1pt,
				font=\large] (Cinfer) at (2.60,-0.27) {Inference $\Delta x_k$ \ $\times N$};
				\node[circle, fill=adaptStroke, text=white, inner sep=0pt, minimum size=4.2mm,
				font=\small\bfseries] at ($(Clearn.west)+(-0.13,0)$) {2};
				\node[circle, fill=adaptStroke, text=white, inner sep=0pt, minimum size=4.2mm,
				font=\small\bfseries] at ($(Cinfer.west)+(-0.13,0)$) {1};
				
				\draw[arr] (-1.30,1.15) -- (Cgen.west);
				\node[var, anchor=south east] at (-0.55,1.21) {$u^{c}_{k}$};
				\draw[arr] (-1.30,-1.20) -- (Csen.west);
				\node[var, anchor=south east] at (-0.55,-1.14) {$e_{k}$};
				\draw[pred] (Cgen.east) -- (5.85,1.15);
				\node[var, anchor=south west, text=adaptStroke] at (5.02,1.21) {$\hat{e}_{k+1}$};
			\end{scope}
			
			% ---------- headers: role of each panel at a glance ----------
			\node[ptitle, anchor=south] at (panelA.north|-ytit)
			{\textbf{(a)} Naive closed loop (NCL-C)};
			\node[psub, anchor=south] at ($(panelA.north|-ytit)+(0,-0.42)$) {baseline};
			\node[ptitle, anchor=south] at (panelB.north|-ytit)
			{\textbf{(b)} Adaptive closed loop};
			\node[psub, anchor=south] at ($(panelB.north|-ytit)+(0,-0.42)$)
			{proposed architecture};
			\node[ptitle, anchor=south] at (panelC.north|-ytit)
			{\textbf{(c)} PC-RNN-I --- the learner};
			\node[psub, anchor=south] at ($(panelC.north|-ytit)+(0,-0.42)$)
			{ours $\cdot$ predictive coding, free energy};
			
			\draw[gray!40, dash pattern=on 1.2mm off 1.2mm, line width=0.3pt]
			($(panelA.north east)!0.5!(panelB.north west)+(0,0.40)$) --
			($(panelA.south east)!0.5!(panelB.south west)+(0,-0.20)$);
			\draw[gray!40, dash pattern=on 1.2mm off 1.2mm, line width=0.3pt]
			($(panelB.north east)!0.5!(panelC.north west)+(0,0.40)$) --
			($(panelB.south east)!0.5!(panelC.south west)+(0,-0.20)$);
			
		\end{tikzpicture}%
	}% end resizebox
	
	\caption{\textbf{Control architectures.} A policy trained once on babbling
		data is improved online, without collecting new data, by correcting its
		reference with an adaptive forward model; we propose a new adaptive forward model, PC-RNN-I, which
		minimises variational free energy. The LSTM policy $f_{control}$ is
		frozen in \textbf{(a)} and \textbf{(b)}, which differ only inside the
		shaded band and in the way the stacked input window is constructed (Eq.~\ref{eq:policy}).
		\textbf{(a)} NCL-C writes the delayed measurement $z^{m}_{k-1}$ straight
		into the window. \textbf{(b)} The measurement instead drives $f_{FW}$,
		whose prediction $\hat{e}_{k+1}$ corrects the next reference; the dashed box
		is the open-loop controller (OL-C, Eq.~\ref{eq:ol-c}), to which this correction is
		the only addition. Any of the compared learners can occupy
		$f_{FW}$. \textbf{(c)}
		PC-RNN-I is an online learner that alternates inference ($\Delta x_k$) and learning
		($\Delta P_k$) over $N$ steps on the free energy $F_k$ and learns its
		precisions.}
	\label{fig:overview}
\end{figure*}
The choice of an adaptive online architecture is grounded in its biological plausibility. For instance, learnable forward models have been associated with the operation of the cerebellum in humans \cite{WOLPERT1998338}. While many such biologically
plausible online mechanisms have been proposed, it has recently been suggested
that these forward models can adapt by minimizing a single objective function,
the Variational Free Energy (VFE) \cite{Adams2013}. Under this framework, forward
models are responsible for constantly making predictions about the sensory
observations of an organism, while adjusting their internal states and
parameters, with the ultimate objective of minimizing surprise. This
minimization can be seen as a process of gradient descent on the VFE, a bound on
the surprise under a generative forward model. While the framework has
shown promising results with rigid robots for both control and planning
\cite{Pezzato2020}\cite{SinghBal2025}, it has never been applied to soft ones.
Inspired by this prior work, we show how accurate and \emph{stable}
(low-variance) predictions can be generated with VFE networks and used to control
a highly nonlinear system, such as a soft robot, in a bio-inspired adaptive
internal model control architecture \cite{WOLPERT1998338}\cite{Garcia1982}.

The main contributions of this work are:
\begin{itemize}
    \item PC-RNN-I, a free-energy-minimizing online learner that, unlike prior predictive-coding RNNs \cite{Annabi2022}, learns its precisions and iterates inference over several steps, achieving the lowest prediction error and variance among all methods, in real time. 
    \item An adaptive internal model controller that, unlike prior work that applies it to feedforward multilayer perceptron (MLP) policies \cite{Nazeer2024}\cite{Kalidindi2019}, corrects the reference of a fixed, learned \emph{recurrent} policy with the online learner above. Crucially, contrary to prior work, naive feedback \emph{raises} the tracking error above that of the open-loop policy (27.3 against 15.8\,mm), while the corrected reference lowers it to 10.0\,mm, with no retraining of the policy.
    \item The first benchmark of recurrent and non-parametric online learners as adaptive forward models for both open-loop and closed-loop tasks on a real cable-driven soft arm. These experiments also mark the first application of free-energy-minimizing networks for soft robot control.
\end{itemize}

\section{Related work}
Robot control with online learning has largely relied on non-parametric Gaussian process (GP) methods \cite{Nguyen-Tuong2011}. For soft robots, these appear as inverse solutions built from forward models trained online with Locally Weighted Projection Regression (LWPR) \cite{Lee2017} \cite{Justin2018}, or as GP regression \cite{Tang2020} \cite{Nazeer2024}. The accuracy of GP methods, however, rests on large kernel matrices whose cost grows with the data, making them difficult to sustain over long execution tasks. The Locally Growing Random Tree of Gaussian Processes (LoG-GP) \cite{Lederer2021} restores real-time applicability and exploits its predictive variance to derive error bounds, but as a safety certificate rather than as a signal that the variance itself shapes closed-loop tracking.

While soft robot control has thus mostly relied on GP-based online learning, the broader machine-learning field has long modelled sequential data with Recurrent Neural Networks (RNNs). Backpropagation through time (BPTT) unrolls the network and trains it as a feedforward one, but requires the entire sequence of past data. Real-Time Recurrent Learning (RTRL) avoids storing this history \cite{Williams1989}, yet scales poorly with the number of parameters, motivating truncated approximations and a family of more efficient, biologically plausible rules that respect properties such as causality and locality \cite{Murray2019}. These were recently unified under a common framework for online learning with RNNs \cite{Owen2020}, where they are evaluated on prediction loss over synthetic sequences. We adopt these algorithms \cite{Owen2020} and, to our knowledge, test them for the first time on a robot dynamics learning task, both in open and closed loop.\\
Biological inspiration from theories of human motor control \cite{WOLPERT1998338} has also played a key role in several controllers based on online learning models~\cite{Nazeer2024} \cite{Kalidindi2019}\cite{Tolu2020}. Among these, CerebNet \cite{Kalidindi2019} is an echo-state-network forward model that adapts only its linear readout over a fixed reservoir, demonstrated on a \emph{simulated kinematic} soft arm whose inverse kinematics was learned in a supervised setting with an MLP, and without comparison to alternative learners. Nazeer et al. apply the same internal model principle to correct the state feedback of a fixed control policy learned by reinforcement and represented as an MLP \cite{Nazeer2024}. In both, the corrected policy acts on the current state alone, and naive feedback is reported as helpful \cite{Kalidindi2019} or as insufficient \cite{Nazeer2024}, never as harmful. Neither examines a recurrent policy driven by a sequence of past states, where we find naive feedback to be harmful: it degrades tracking below the open-loop policy, and only routing the measurement through an online reference correction recovers and improves it. \revised{Such a policy is well motivated for these arms: an explicit window of past actions, rather than positions, was recently shown decisive for capturing their memory-dependent dynamics, and realised with an LSTM \cite{Nazeer2026}.} \revised{More broadly, correcting the reference with a forward model is, structurally, adaptive internal model control \cite{Garcia1982}, though recent learning-based variants rarely present it as such.}\\
More recently, learning in humans has been framed as a process of VFE minimization \cite{SMITH2022102632} and motivated new bio-inspired methods for image classification and reconstruction \cite{SALVATORI2026108161}. Importantly, it has also been applied to online learning of models with an RNN structure on a simulated pendulum and on human-motion prediction \cite{Millidge2024}\cite{Annabi2022}. These networks, however, fix their precisions, take a single inference step, and have been demonstrated only for open-loop prediction, even though both precision and inference iterations are known to play an important role in performance \cite{BAIOUMY2022285}\cite{Millidge2022}.\\
Building on this bio-inspired line of work, we propose an online learning strategy for Predictive Coding RNNs that instead learns its precisions and iterates inference and learning over several steps, and we test it for the first time on a cable-driven soft arm. We thereby address three gaps left open above: the open-loop selection criterion is never validated against closed-loop tracking; the effect of feedback around a learned recurrent policy, a natural choice for dynamical systems \cite{Laschi2023} \cite{Nazeer2026}, is unstudied; and, to our knowledge, no study has benchmarked non-parametric and recurrent online learners as adaptive forward models on a real soft arm in a feedback loop.
\section{Methods}
\subsection{Online learning algorithm}\label{sec:online_learning}
We describe PC-RNN-I and how its state and parameters adapt online through VFE minimization. 
Let $x_k \in \mathbb{R}^n$ be the unknown hidden state and $y_k \in \mathbb{R}^m$ the observations at time $k$. A discrete-time generative model can be described by a stochastic difference equation:  
\begin{align}\label{eq:genmodel}
    \hat{x}_{k+1} &= W^{k}_r f(x_{k}) + W^{k}_{in} u_{k} + b^{in}_{k} + \omega^{k}_{x} \nonumber \\
    \hat{y}_{k} &= W^{k}_{out} f(x_{k}) + b^{out}_{k} + \omega^{k}_{y}   
\end{align}
where $W^{k}_r \in \mathbb{R}^{n \times n}$, $W^{k}_{in}\in \mathbb{R}^{n \times p}$ and $W^{k}_{out}\in \mathbb{R}^{m \times n}$ are respectively the state transition, input and output matrices at time $k$, and $b^{in}_{k}$, $b^{out}_{k}$ unknown biases. The activation $f()$ is the hyperbolic tangent, as in \cite{Annabi2022}.
We assume normally distributed uncorrelated state noise $\omega^{k}_x \sim \mathcal{N}(0, {}_{k}\Pi^{-1}_x)$  and output noise $\omega^{k}_y \sim \mathcal{N}(0, {}_{k}\Pi^{-1}_y)$, where ${}_{k}\Pi_x$ and ${}_{k}\Pi_y$ are the precision matrices (inverse variance), assumed diagonal, with terms collected in ${}_{k}\pi_x=diag({}_{k}\Pi_x)$ and ${}_{k}\pi_y=diag({}_{k}\Pi_y)$. Under these assumptions the VFE is a squared loss through the Laplace approximation \cite{BUCKLEY2017}, and takes the form \cite{SMITH2022102632}:
\begin{align} \label{eq:discrete_vfe}
		F_k & = \dfrac{1}{2} \sum^{m}_{\alpha=1} ({}_{k}\pi_y^{\alpha}(\epsilon^{\alpha}_y)^2 -\ln({}_{k}\pi_y^{\alpha}))  + \nonumber \\
		&\dfrac{1}{2} \sum^{n}_{\alpha=1} ({}_{k}\pi_x^{\alpha}(\epsilon^{\alpha}_x)^2 -\ln({}_{k}\pi_x^{\alpha})) + C \nonumber \\
		{}_k\epsilon_y &=  y_k - W^{k}_{out} f(x_{k}) - b^{out}_{k} \nonumber \\
		{}_k\epsilon_x &= x_k - W^{k}_r f(x_{k-1}) - W^{k}_{in} u_{k-1} - b^{in}_{k}
\end{align}
where ${}_{k}\pi_x^{\alpha}$, ${}_{k}\pi_y^{\alpha}$ are the $\alpha$-th precision components at time $k$ and $C$ a constant. The VFE depends on the state and output prediction errors ${}_k\epsilon_x$, ${}_k\epsilon_y$. The algorithm has two steps: state inference for $N_{\mathrm{inf}}$ steps, then parameter learning for $N_{\mathrm{learn}}$ steps at fixed hidden-state posterior, summarised in Alg.~\ref{alg:full_online_algorithm}. Throughout we set $N_{\mathrm{inf}}=N_{\mathrm{learn}}=N$; decoupling the two depths is left to future work. With $\odot$ the elementwise product and the precision-weighted errors $\xi_y = {}_{k}\pi_y \odot {}_k\epsilon_y$, $\xi_x = {}_{k}\pi_x \odot {}_k\epsilon_x$, differentiating \eqref{eq:discrete_vfe} gives the closed-form gradients
\begin{align} \label{eq:gradients}
\dfrac{\partial F_k}{\partial x_k} &= \xi_x - f'(x_k) \odot \big( W^{k\top}_{out} \xi_y \big) \nonumber \\
\dfrac{\partial F_k}{\partial W^k_{out}} &= -\xi_y f(x_k)^{\top}, \quad
\dfrac{\partial F_k}{\partial W^k_{r}} = -\xi_x f(x_{k-1})^{\top} \nonumber \\
\dfrac{\partial F_k}{\partial W^k_{in}} &= -\xi_x u_{k-1}^{\top}, \quad
\dfrac{\partial F_k}{\partial b^{out}_k} = -\xi_y, \quad
\dfrac{\partial F_k}{\partial b^{in}_k} = -\xi_x \nonumber \\
\dfrac{\partial F_k}{\partial\, {}_{k}\pi_y^{\alpha}} &= \dfrac{1}{2}\Big( (\epsilon^{\alpha}_y)^2 - \dfrac{1}{{}_{k}\pi_y^{\alpha}} \Big), \;\;
\dfrac{\partial F_k}{\partial\, {}_{k}\pi_x^{\alpha}} = \dfrac{1}{2}\Big( (\epsilon^{\alpha}_x)^2 - \dfrac{1}{{}_{k}\pi_x^{\alpha}} \Big)
\end{align}
 \revised{We clip each precision component to $[\pi_{\min},\pi_{\max}]=[10^{-3},10]$ after every update.}
 This model extends the Predictive Coding Recurrent Neural Network with Hidden Causes (PC-RNN-HC) of \cite{Annabi2022}, which considers neither known inputs $u_{k}$ with their weights $W^k_{in}$ nor the output biases $b^{out}$; hence the name \emph{with known Inputs}. These modifications align it with the conventional RNNs of the online learning literature \cite{Owen2020}, allowing comparison at matched capacity. It is also structurally close to the temporal predictive coding network of \cite{Millidge2024}, but adds bias learning. Contrary to both prior works, we learn rather than fix the precisions and take multiple gradient descent steps, which we show yields more accurate and precise predictions in open- and closed-loop tasks. \revised{PC-RNN-I is an algorithmic extension of an existing family rather than a new class of model; its benchmarking against online learners and its closed-loop deployment on a soft robot are separate empirical contributions.}
\begin{algorithm}[t!]
    \caption{Online learning algorithm}\label{alg:full_online_algorithm}
    \begin{algorithmic}
        \Require $x_0, W^{0}_{r}, W^{0}_{\mathrm{in}}, b^{\mathrm{in}}_{0}, b^{\mathrm{out}}_{0}, W^{0}_{\mathrm{out}}, {}_0\pi_x, {}_0\pi_y$ \Comment{Init}
        \ForAll{$k \in \{1,\dots,K-1\}$}
        \State $x^0_k \gets x_{k-1}$ \Comment{Initialize current state posterior}
        \State $P_k \gets \{W^k_{r}, W^k_{\mathrm{in}}, W^k_{\mathrm{out}}, b^{\mathrm{in}}_k, b^{\mathrm{out}}_k\}$
        \State $P^0_k \gets P_{k-1}$ \Comment{Initialize current parameter posterior}
        \State $y_{k} \gets \textsc{execute\_task}(u_{k})$ \Comment{Get new observation}
        \ForAll{$i \in \{0,\dots,N_{\mathrm{inf}}-1\}$}
        \State $x^{i+1}_k \gets x^{i}_{k} - \eta \, \dfrac{\partial F_k(x^i_{k},P^0_k, y_k)}{\partial x_{k}}$ \Comment{Inference}
        \State ${}_k\pi^{i+1} \gets \mathrm{clip}\big({}_k\pi^{i} - \eta \, \partial F_k / \partial\, {}_k\pi, \pi_{\min}, \pi_{\max}\big)$
        \EndFor
        \ForAll{$i \in \{0,\dots,N_{\mathrm{learn}}-1\}$}
        \State $P^{i+1}_k \gets P^{i}_{k} - \eta \, \dfrac{\partial F_k(x^{N_{\mathrm{inf}}}_{k}, P^i_k, y_k)}{\partial P_{k}}$ \Comment{Learning}
        \EndFor
        \EndFor
    \end{algorithmic}
\end{algorithm}
%%%%%%%%%%%%%%%%%%%%%%%%%%%%%%%%%%%%%%%%%%%%%%%%%%%%%%%%%%%%%%%
\subsection{Adaptive Internal Model Control}\label{sec:adaptive_internal_model}
To track configuration space trajectories we design a control scheme with two components. The first is an LSTM control policy trained on babbling data, with an input window of length three: at step $k$ it takes the target configuration $z_{k} \in \mathbb{R}^c$, the previous configurations $z_{k-1}$ and $z_{k-2}$, and the previous three control inputs $u_{k-1} \in \mathbb{R}^a$, $u_{k-2}$ and $u_{k-3}$ (encoder angles), an action history shown decisive for these arms \cite{Nazeer2026}. The commanded motor angle is then:
\begin{equation}\label{eq:policy}
    u^c_k = f_{control}(z_{k}, z_{k-1}, z_{k-2}, u_{k-1}, u_{k-2}, u_{k-3}) 
\end{equation}
In particular, when the learned policy is driven solely by the reference trajectory $z^r$ and the past measured motor angles $u^m$, we define the open-loop controller (OL-C) as:
\begin{equation}\label{eq:ol-c}
    u^{c}_k = f_{control}(z^r_{k}, z^r_{k-1}, z^r_{k-2}, u^m_{k-1}, u^m_{k-2}, u^m_{k-3}) 
\end{equation}
When instead the learned policy receives as feedback the configuration space measurements $z^m$, rather than only the reference trajectory, we define the ``naive'' closed-loop controller (NCL-C):
\begin{equation}\label{eq:ncl-c}
    u^{c}_k = f_{control}(z^r_{k}, z^m_{k-1}, z^m_{k-2}, u^m_{k-1}, u^m_{k-2}, u^m_{k-3}) 
\end{equation}
To improve the fixed learned policy, we introduce as a second component an adaptive forward model $f_{FW}$, yielding an adaptive internal model control architecture \cite{Garcia1982}, see Fig. \ref{fig:overview}. Specifically, it takes as input the current commanded control inputs $u^{c}_{k}$ and current tracking error $e_k = z_{k}^{r} - z^m_k$, and predicts directly the expected configuration space error:
\begin{align}
    \hat{e}_{k+1} &= f_{FW}(u^{c}_{k}, e_k)
\end{align}
The forward model uses the current tracking error to keep an updated internal representation of the system generating the data, held as parameters (RNN methods) or stored data points (GP methods). Deployed with the learned policy, the predicted error modifies the next reference configuration and next control command as:
\begin{align}
    \Tilde{z}^r_{k+1} &= z^r_{k+1} + \hat{e}_{k+1} = z^r_{k+1} + f_{FW}(u^{c}_{k}, e_{k}) \\
    u^c_{k+1} &= f_{control}(\Tilde{z}^r_{k+1}, \Tilde{z}^r_{k}, \Tilde{z}^r_{k-1}, u^m_{k}, u^m_{k-1}, u^m_{k-2}) \nonumber
\end{align}
By continuously adapting the predicted errors, this rule feeds the controller not the desired reference (possibly unachievable) but a corrected one that accounts for unmodeled effects. Crucially, the corrected reference keeps the policy's input window reference-like, whereas NCL-C writes into it a measured and discontinuous sequence. As we will see, this allows us to improve on the naive feedback of NCL-C. \revised{Actuation is bounded by construction: $f_{control}$ ends in a sigmoid confining its output to the babbling actuation range, and the command is clipped to the cable-safe limits.}
\begin{figure}[t]
    \centering
    \begin{tikzpicture}
        \node[anchor=south west,inner sep=0] (armimg) at (0,0)
            {\includegraphics[width=0.36\textwidth]{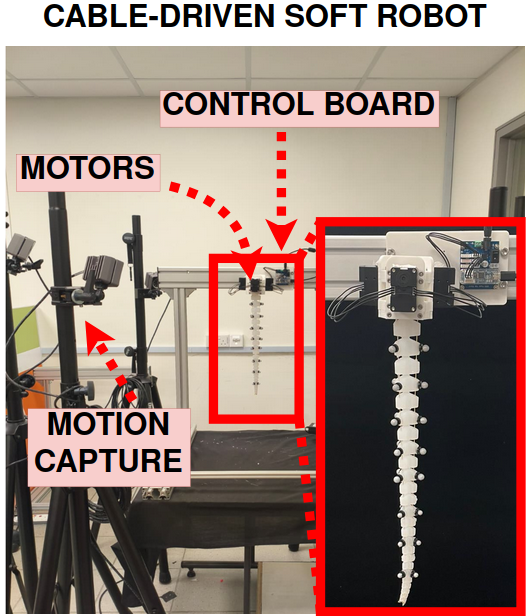}};
        \begin{scope}[x={(armimg.south east)},y={(armimg.north west)}]
            % marker stations that are present but not tracked (dashed)
            \foreach \cx/\cy/\rx in {0.7708/0.4358/0.0398, 0.7708/0.3173/0.0360,
                                     0.7708/0.2249/0.0304, 0.7717/0.1185/0.0238}
                \draw[orange,line width=0.45pt,dash pattern=on 1.1pt off 1.1pt]
                      (\cx,\cy) ellipse [x radius=\rx, y radius=0.0135];
            % the four stations used as backbone points (solid)
            \foreach \cx/\cy/\rx in {0.7721/0.3763/0.0351, 0.7726/0.2670/0.0322,
                                     0.7726/0.1664/0.0247, 0.7689/0.0673/0.0209}
                \draw[green!85!black,line width=0.55pt]
                      (\cx,\cy) ellipse [x radius=\rx, y radius=0.0135];
            \foreach \cy/\lab in {0.3763/1, 0.2670/2, 0.1664/3, 0.0673/4}{
                \draw[green!85!black,line width=0.45pt] (0.812,\cy) -- (0.868,\cy);
                \node[green!85!black,anchor=west,font=\scriptsize] at (0.870,\cy) {$p_{\lab}$};}
        \end{scope}
    \end{tikzpicture}
    \caption{The cable-driven soft arm used in the experiments. Three Dynamixel motors pull separate cables to move the robot body. Markers sit in left--right pairs at eight stations; only the four in solid green ($p_1$--$p_4$, base to tip) are tracked, the dashed ones are not.}
    \label{fig:cabledriven_setup}
\end{figure}
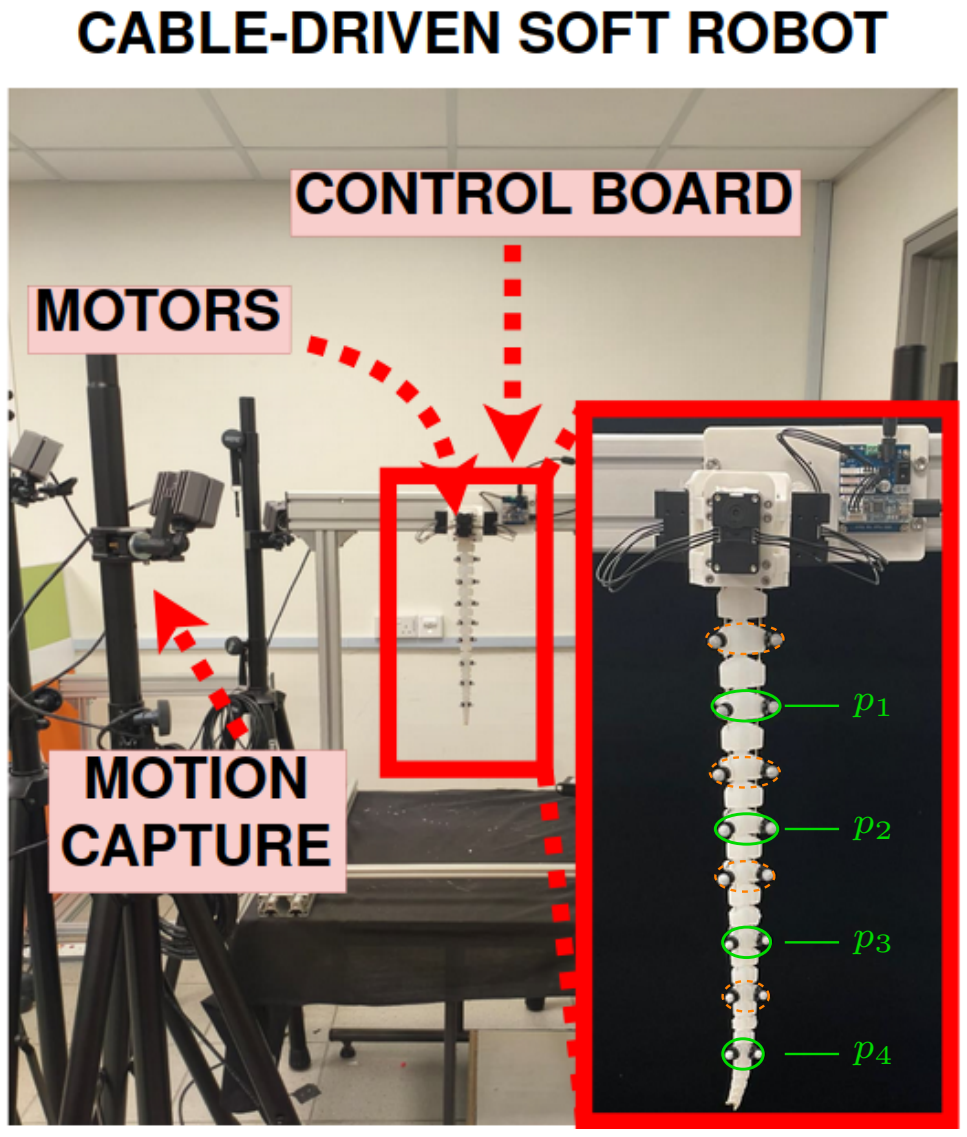

%%%%%%%%%%%%%%%%%%%%%%%%%%%%%%%%%%%%%%%%
\begin{figure*}
    \centering
    \includegraphics[width=0.98\linewidth]{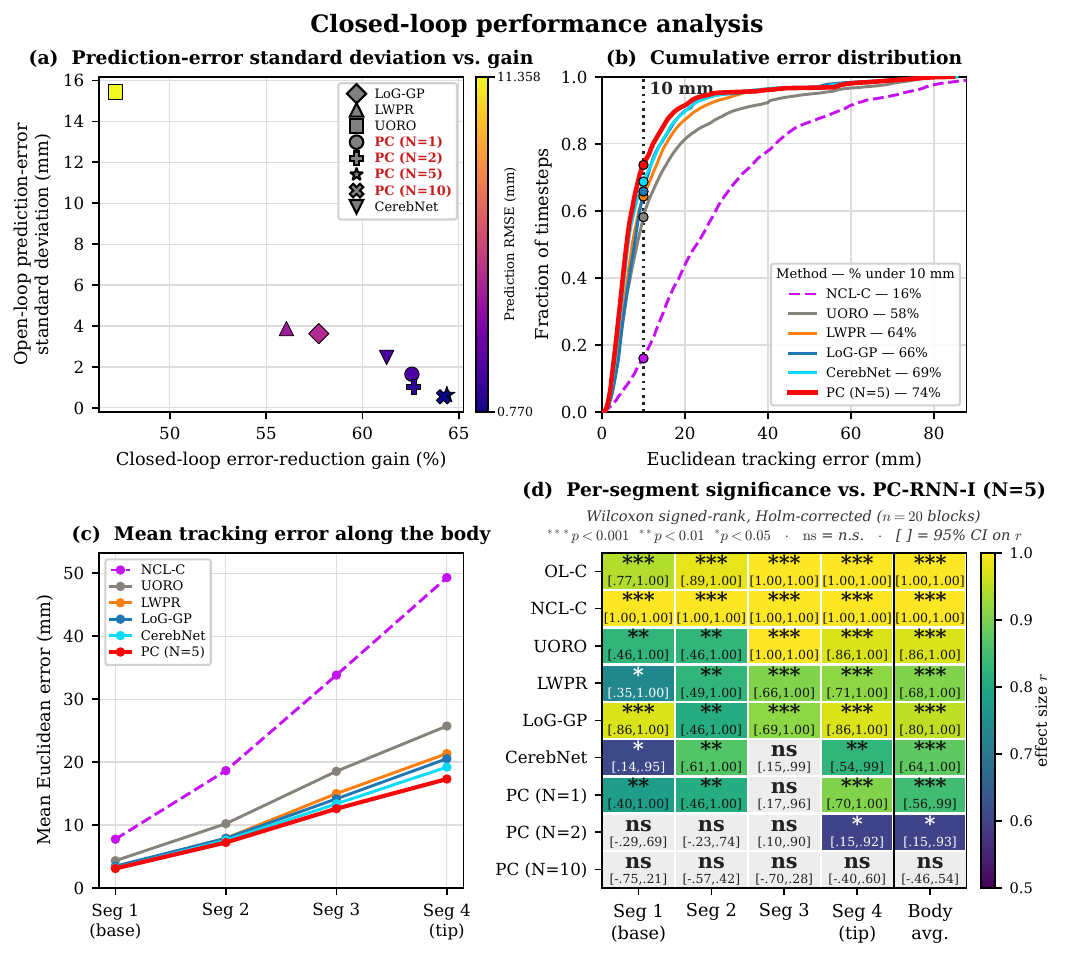}
\caption{Closed-loop tracking performance (20 tests per method).
\textbf{(a)} Error-reduction gain over NCL-C against the standard deviation of the
forward-model prediction error (its variability), colored by prediction RMSE.
\textbf{(b)} Cumulative distribution of the Euclidean tracking error (fraction
of timesteps below a given error). The marker reports the fraction below the $10$\,mm threshold. \textbf{(c)} Mean Euclidean error per body segment, from base to tip. \textbf{(d)} Per-segment comparison against PC-RNN-I ($N{=}5$) (pairwise Wilcoxon signed-rank, Holm-Bonferroni corrected). Cell color is the
rank-biserial effect size~$r$ (how large the gap is). The significance levels are
$^{*}p{<}0.05$, $^{**}p{<}0.01$, $^{***}p{<}0.001$, n.s.\ = not significant and brackets give the 95\% bootstrap confidence interval on~$r$ over the 20 blocks.}
    \label{fig:closed_loop_performance}
\end{figure*}
\begin{table}[t]
\centering
\caption{Whole-body (all four markers) and tip (most distal) tracking over 20 blocks (5 trajectories $\times$ 4 conditions). \emph{Gain}: \% reduction in mean Euclidean error vs.\ NCL-C; \emph{Error}: that error in mm. $<$10\,mm: share of time-steps below that whole-body error. \emph{Best}: blocks won, and the ordering.}
\label{tab:ranking}
\begin{tabular}{lrrrrrr}
\toprule
& & \multicolumn{2}{c}{Whole body} & \multicolumn{2}{c}{Tip} & \\
\cmidrule(lr){3-4}\cmidrule(lr){5-6}
Method & Best & Gain & Error & Gain & Error & $<$10\,mm \\
 & (/20) & (\%) & (mm) & (\%) & (mm) & (\%) \\
\midrule
PC (N=10) & 9/20 & 64.2 & 10.1 & 63.4 & 17.5 & 73.2 \\
\textbf{PC (N=5)} & 4/20 & 64.3 & 10.0 & 63.8 & 17.3 & 73.7 \\
PC (N=2) & 4/20 & 62.6 & 10.4 & 62.0 & 18.3 & 72.1 \\
CerebNet & 1/20 & 61.2 & 10.8 & 60.1 & 19.2 & 68.7 \\
LWPR & 1/20 & 56.0 & 11.8 & 55.1 & 21.3 & 64.3 \\
UORO & 1/20 & 47.1 & 14.7 & 47.1 & 25.7 & 58.1 \\
PC (N=1) & 0/20 & 62.5 & 10.4 & 61.8 & 18.1 & 71.9 \\
LoG-GP & 0/20 & 57.7 & 11.5 & 56.4 & 20.5 & 65.7 \\
OL-C & 0/20 & 42.7 & 15.8 & 41.7 & 28.3 & 44.8 \\
\midrule
NCL-C & $-$ & 0.0 & 27.3 & 0.0 & 49.3 & 15.9 \\
\bottomrule
\end{tabular}
\end{table}

\begin{table}[t]
\centering
\caption{Open-loop one-step prediction RMSE over 5 test trajectories (5974 samples), mean $\pm$ s.d.\ across seeds, best first.}
\label{tab:openloop_full}
\begin{tabular}{lr@{\hskip 1.2em}lr}
\toprule
Method & RMSE (mm) & Method & RMSE (mm) \\
\midrule
PC (N=10) & 0.4\,$\pm$\,0.01 &  KERNL & 6.6\,$\pm$\,0.40 \\
PC (N=5) & 0.4\,$\pm$\,0.01 & Rev-KF-RTRL & 6.6\,$\pm$\,0.39 \\
PC (N=2) & 0.7\,$\pm$\,0.02 & KF-RTRL & 6.6\,$\pm$\,0.40 \\
PC (N=1) & 1.2\,$\pm$\,0.03 & RTRL & 6.6\,$\pm$\,0.40 \\
LWPR & 2.3\,$\pm$\,0.22 & RFLO & 6.6\,$\pm$\,0.41 \\
CerebNet & 2.6\,$\pm$\,0.08 & DNI & 6.7\,$\pm$\,0.41 \\
LoG-GP & 4.2\,$\pm$\,0.01 & E-BPTT & 6.8\,$\pm$\,0.41 \\
UORO & 6.6\,$\pm$\,0.40 & F-BPTT & 6.9\,$\pm$\,0.42 \\
\bottomrule
\end{tabular}
\end{table}

\begin{table}[t]
\centering
\caption{Closed-loop tracking over 20 blocks (5 trajectories $\times$ 4 conditions). \emph{Gain}: \% reduction in mean Euclidean error vs.\ NCL-C. \emph{Best}: blocks won. Blocks average 1194 steps (1055--1587): 119\,s at 10\,Hz, 60\,s at 20\,Hz. Bold: best in column.}
\label{tab:open_closed}
\setlength{\tabcolsep}{5pt}
\begin{tabular}{l|rr|rrrr}
\toprule
 & \multicolumn{2}{c|}{Overall} & \multicolumn{4}{c}{Gain by condition (\%)} \\
\cmidrule(lr){2-3}\cmidrule(lr){4-7}
Method & \shortstack{Gain\\(\%)} & Best & \shortstack{10\,Hz\\Nom.} & \shortstack{10\,Hz\\Fault} & \shortstack{20\,Hz\\Nom.} & \shortstack{20\,Hz\\Fault} \\
\midrule
PC (N=5) & \textbf{64.3} & 4/20 & 73.3 & 56.4 & \textbf{73.8} & 53.9 \\
PC (N=10) & 64.2 & \textbf{9/20} & \textbf{73.4} & \textbf{56.5} & 72.8 & \textbf{54.0} \\
PC (N=2) & 62.6 & 4/20 & 72.4 & 55.9 & 68.9 & 53.3 \\
PC (N=1) & 62.5 & 0/20 & 70.9 & 54.2 & 72.6 & 52.4 \\
CerebNet & 61.2 & 1/20 & 71.4 & 53.7 & 67.0 & 52.8 \\
LoG-GP & 57.7 & 0/20 & 65.7 & 49.7 & 67.3 & 48.0 \\
LWPR & 56.0 & 1/20 & 66.7 & 52.6 & 63.4 & 41.4 \\
UORO & 47.1 & 1/20 & 53.8 & 42.7 & 47.2 & 44.8 \\
\midrule
OL-C & 42.7 & 0/20 & 48.0 & 42.7 & 39.7 & 40.5 \\
\bottomrule
\end{tabular}
\end{table}

%%%%%%%%%%%%%%%%%%%%%%%%%%%%%%%%%%%%%%%%%%%%%%%%%%%%%%%%%%%%%%%%%%%%%%%%%%%%%%%%%%%
\section{Experiments}
We evaluate every method on the same cable-driven soft arm in two regimes: an
\emph{open-loop} forward-prediction task that isolates and ranks each model's predictive behavior, and a \emph{closed-loop} shape-tracking task that measures how those predictions behave once placed inside a controller.

\subsection{Experimental platform}
We use a cable-driven spiraling soft robot made of a single silicone body
\cite{Huang2025}, actuated by three Dynamixel motors through three cables attached
to the tip. \revised{OptiTrack markers sit in left--right pairs at eight stations; we track
every second one (positioned around 25\%, 50\%, 75\% and 100\% of the robot length), each pair forming a rigid body
whose centroid is one backbone point (Fig.~\ref{fig:cabledriven_setup}).} The four
points give $z_k\in\mathbb{R}^{12}$ and the actuation vector is $u_k\in\mathbb{R}^{3}$,
letting us evaluate not only tip tracking but full shape control.

\subsection{Compared methods}
We compare two families of online forward-model learners: the popular non-parametric ones and the online recurrent ones. For the former we select LWPR
\cite{Lee2017} and LoG-GP \cite{Lederer2021}, given their proven computational efficiency. For the latter, we compare all the RNNs unified in \cite{Owen2020}
(RTRL, UORO, KF-RTRL, RFLO, KeRNL, DNI, and BPTT variants), the echo state network proposed in \cite{Kalidindi2019} and our PC-RNN-I at $N\in\{1,2,5,10\}$
inference and learning steps. For a fair comparison we fix the number of states of
all recurrent methods, including ours, to $n=100$. \revised{PC-RNN-I and the recurrent learners unified in \cite{Owen2020} share the same structure and variables, so this makes them parameter-matched: each adapts the same 11612 weights and biases, and PC-RNN-I adds only its 112 precisions. UORO therefore acts as a parameter-matched comparison.} We cap LoG-GP at 100 local models of up to 100 points each, and let LWPR update its distance metric online. We initialize all recurrent weights as in \cite{Owen2020}, and set the learning rate of all recurrent methods to $\eta=0.001$. 
We evaluate the full set in open loop. Then in closed loop, where each forward model is
embedded in the adaptive internal-model controller described in 
Sec.~\ref{sec:adaptive_internal_model}, we retain a
representative subset of the learners. In particular, we select two representative recurrent learners in terms of open-loop root-mean-square error (RMSE): CerebNet, and UORO standing for the family unified in \cite{Owen2020}, whose members are indistinguishable on this dataset. We add the widely used LWPR, and the real-time LoG-GP, as well as PC-RNN-I (PC for short). 
Furthermore, we compare them all against two non-adaptive reference controllers from Sec.~\ref{sec:adaptive_internal_model}: the open-loop policy (OL-C) and the naive
closed-loop policy (NCL-C).

\subsection{Open-loop prediction}
We drive the robot with an actuation-space random trajectory and record the actuation-position
time series synchronously at the control rate, unfiltered and unresampled, expressing positions in the base-marker frame at the start of the recording and min--max normalizing every channel to $[0,1]$ (errors are reported in mm, after denormalization), repeating this at two increasingly fast actuation frequencies (10 and 20 Hz). Each
recording defines an online forward-dynamics learning task in which a method
predicts the next configuration from the current actuation and state before adapting
on it. \revised{Every learner is instantiated afresh per recording, never reset within it, and carries no state, parameter, precision or memory across recordings, conditions or seeds.} Stochastic learners are run with five fixed seeds shared across methods, generating 25 tests per method.

\subsection{Closed-loop shape tracking}
We deploy the learners as adaptive forward models in a configuration-space
trajectory-tracking task. We first collect 10000 babbling points (1000 seconds) by running a random trajectory at 10\,Hz, \revised{split 80/20 into contiguous train and validation blocks,} and use them to train, once, a fixed control policy
$f_{control}$. We select a single-layer LSTM with 128 units followed by a linear layer and a sigmoid output, \revised{fed a 3-step window of past configurations and actuations and trained with BPTT under a mean-squared-error loss on the last step, using Adam \cite{Kingma2014} (learning rate $10^{-3}$, batch size 64, 100 epochs) and retaining the lowest-validation-loss epoch.}
This policy is held fixed across all closed-loop conditions, so that any difference
in performance is attributable to the forward model. We evaluate over a $2\times2$
protocol crossing actuation frequency (10\,Hz, the training frequency, vs.\ 20\,Hz,
faster than seen in training) with robot state (nominal vs.\ faulted). The fault temporarily freezes
motor~1 from sample 400 to 900, emulating a blocked cable. \revised{We use five continuous
test trajectories per condition, spanning 1055--1587 steps (106--159\,s at 10\,Hz,
53--79\,s at 20\,Hz), for twenty tracking runs per method.} Learners are run with a single fixed seed shared across methods.

\section{Results and discussion}
\subsection{Open Loop Performance}
Table~\ref{tab:openloop_full} reports the open-loop prediction RMSE. Even with a single inference iteration ($N{=}1$), PC-RNN-I outperforms every other method, by 1.1 mm against the best non-parametric baseline (LWPR) and by at least 5.4 mm against the recurrent learners unified in~\cite{Owen2020}; further steps lower its RMSE to 0.4 mm. We use this ranking to select for the closed-loop task, alongside PC-RNN-I, CerebNet as the best remaining recurrent learner and \revised{UORO for the unified RNN family~\cite{Owen2020}, whose members are not separable on this dataset (6.6--6.9 mm).} As the next section shows, however, this open-loop RMSE ranking does not translate directly into the corresponding closed-loop tracking improvements.
\begin{table}[t]
\centering
\caption{Per-step computation time. \emph{PU}: adaptive forward model (predict + online update). \emph{Total}: PU + fixed LSTM policy inference; computation only, excluding motion-capture reception and motor communication. 50\,ms is the 20\,Hz control period. Measured on an Intel Core i7-11800H, non-real-time Ubuntu kernel, single Python process. float32 (PC-RNN-I, policy), float64 elsewhere; start-up model state $<$1\,MB except LoG-GP (98\,MB, pre-allocated).}
\label{tab:timing}
\begin{tabular}{lrrrr}
\toprule
& Fwd. (PU) & \multicolumn{3}{c}{Total computation} \\
\cmidrule(lr){2-2}\cmidrule(lr){3-5}
Method & Avg [ms] & Avg [ms] & p99 [ms] & \% $\le$50 ms \\
\midrule
LWPR & 0.10 & 2.68 & 4.88 & 100.00 \\
CerebNet & 0.42 & 2.98 & 5.85 & 100.00 \\
UORO & 1.34 & 3.79 & 7.39 & 100.00 \\
LoG-GP & 1.59 & 4.02 & 7.67 & 100.00 \\
PC (N=1) & 2.77 & 5.26 & 10.00 & 100.00 \\
PC (N=2) & 3.98 & 6.40 & 13.09 & 100.00 \\
PC (N=5) & 6.91 & 9.16 & 19.59 & 100.00 \\
PC (N=10) & 10.55 & 12.60 & 27.54 & 99.99 \\
\bottomrule
\end{tabular}
\end{table}

\begin{figure*}
	\centering
	\includegraphics[width=0.98\linewidth]{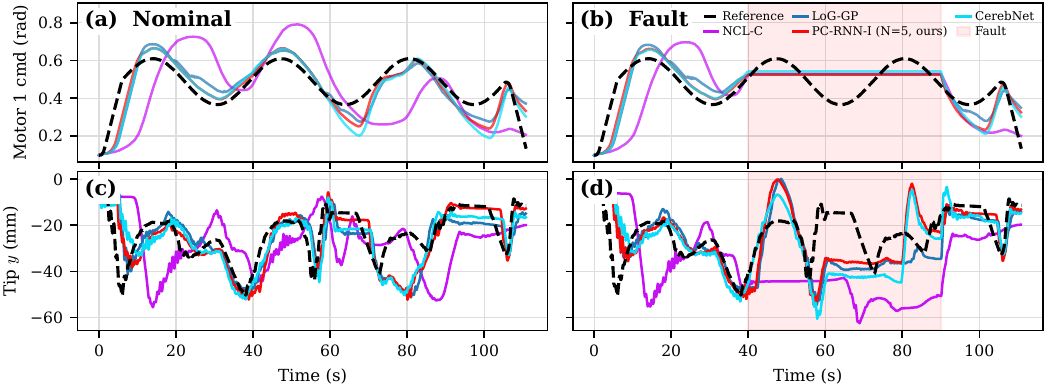}
	\caption{Closed-loop tracking on a test trajectory at 10\,Hz.
		Top row: command to motor~1, the actuator frozen in the fault condition;
		bottom row: tip coordinate along the $y$ axis. Left column nominal
		(a,~c), right column fault (b,~d) with the fault window shaded.}
	
	\label{fig:closed_loop_tracking}
\end{figure*}
\subsection{Closed-loop performance}
In Table \ref{tab:ranking} we rank the forward models by their percentage tracking improvement relative to the naive closed-loop policy (NCL-C, Eq.~\ref{eq:ncl-c}). The first key result is that naively closing the loop with an LSTM-based policy (NCL-C) degrades tracking below the open-loop policy itself: 27.3 mm against 15.8 mm mean whole-body error, and below the 10\,mm threshold for 15.9\% of time-steps against 44.8\%. Indeed, if the controller cannot rapidly track the first few reference sequences, the reference and measured input sequences diverge, creating a discontinuous input pose sequence never seen by the learned policy. This can be mitigated by dynamically adjusting the reference by the current error back towards the actual pose of the robot.\\
Our second key finding is that, under the shared fixed initialization, the best of such corrections is generated by the PC-RNN-I methods (up to 64.3\% average gain, 3.1 percentage points above CerebNet), and win 17 of the 20 test blocks, the remaining three going to CerebNet, LWPR and UORO (Table~\ref{tab:open_closed}).

 Our third key result is that \revised{the tracking gain is associated with the overall prediction quality}, defined by lower mean \textit{and} lower variance together (Fig.~\ref{fig:closed_loop_performance}-a), rather than with mean error alone. Furthermore, the gain plateaus at $N{=}5$, suggesting that beyond a certain prediction quality the loop is limited by the fixed policy, actuation and sensing rather than by further refinement of the forward model. At the other extreme, UORO fails to produce stable, low-variance predictions and is outperformed by the classic LWPR baseline (by 8.9 percentage points of tracking gain). \revised{The open- and closed-loop rankings disagree in two places, both involving LWPR: it predicts more accurately than CerebNet in open loop (2.3 against 2.6 mm) yet yields 5.2 percentage points less tracking gain, and it likewise outpredicts LoG-GP while tracking worse than it.}
 
Fig.~\ref{fig:closed_loop_tracking} shows this on a single test trajectory: the corrected reference keeps the tip near the target while the actuator is frozen. Because these averages summarize errors accumulated over long trajectories, we also compute the cumulative distribution of the tracking error, pooled across conditions and trajectories and reported as descriptive only (Fig.~\ref{fig:closed_loop_performance}-b). PC-RNN-I ($N{=}5$) holds the error below a given threshold for a larger fraction of time-steps than any competitor. Concretely, at a 10\,mm threshold PC-RNN-I ($N{=}5$) covers 5.0 percentage points more trajectory time-steps than CerebNet and 9.4 percentage points more than the LWPR baseline.

These figures average over the segments along the robot body, so in Fig.~\ref{fig:closed_loop_performance}-c we break the tracking error down per segment. Every controller degrades as the segment moves away from the base, since the tip-attached cables make distal motion increasingly dynamic. PC-RNN-I ($N{=}5$) separates from the other methods progressively along the body, with its largest margin at the most distal segment (1.9 mm on average against CerebNet).

Because every method is evaluated on the same 20 trajectory–condition pairs and the prediction errors cannot be assumed normally distributed, we use a paired rank-based test (the Wilcoxon signed-rank test). Since a single p-value is fragile on a small sample, we report alongside it the rank-biserial effect size~$r$ with a 95\% bootstrap confidence interval over the 20 blocks, so that a significant result resting on a small effect is not over-interpreted. 

Fig.~\ref{fig:closed_loop_performance}-d reports these quantities for the pairwise comparisons against PC-RNN-I ($N{=}5$). Our method differs significantly from the baselines at most segments (p<0.05), with the effect size growing as the segment moves away from the base. Significance is not perfectly consistent: against CerebNet the third segment does not pass the 0.05 threshold (p=0.054), though its effect-size interval still excludes zero ($r{=}0.62$, 95\% CI $[0.15,0.99]$). The effect size follows a clearer trend, growing from base to tip, consistent with the larger dynamic demands on distal segments.

Table~\ref{tab:timing} reports the per-step computation time. Every method stays within the 50\,ms budget for 100\% of steps except PC-RNN-I ($N{=}10$), at 99.99\%, mostly due to a non-real-time operating system. Because the PC learning rules are local, cost grows linearly with the number of steps ($O(N)$); combined with the gain saturating at $N{=}5$, \revised{this makes $N{=}5$ an empirical accuracy--cost trade-off rather than a validated optimum.} The best-tracking PC configurations are also the most expensive, so at higher rates they would exceed the budget before the cheaper baselines, though $N{=}5$ retains a large margin at the rates tested. 

\revised{These results reflect fixed hyper-parameters, such as the number of hidden states $n=100$ and the learning rate $\eta$, and a single LSTM-based inverse model structure. We did not tune them per method: a fair comparison would require either a sweep per learner or a unified tuning protocol, both beyond this letter. $N$ is also reported as a joint update depth, leaving the roles of inference and learning unresolved. Future work would separate the two depths, contrast fixed against learned precisions and a frozen against an online forward model,  and assess whether the $N=5$ plateau shifts with different actuation and sensing, alongside such a tuning study, multi-seed initializations, alternative policy architectures and other morphologies.} 
%%%%%%%%%%%%%%%%%%%%%%%%%%%%%%%%%%%%%%%%%%%%%%%%%%%%%%%%%%%%%%%%%%%%%%%%%%%%%%%%%%%%
\section{Conclusions}
We proposed PC-RNN-I, a bio-inspired online learner for prediction and shape control grounded in the free energy principle. Unlike prior predictive-coding networks, it iterates inference and learning over several steps and learns rather than fixes its precisions, yielding both lower prediction error and lower variance. Deploying it as the adaptive forward model of an internal-model controller, we showed on a real cable-driven soft arm that open-loop accuracy does not predict closed-loop tracking, \revised{which instead tracks the overall prediction quality, in terms of low mean \emph{and} low variance}. Importantly, this architecture improves a \revised{recurrent} policy trained from a small babbling dataset, \revised{without an additional offline training dataset}, whereas naively closing the loop around the same policy degrades it. In the first such comparison, we benchmarked it against non-parametric and recurrent online learners in open and closed loop, under faster-than-training trajectories and a temporary actuation fault, achieving the lowest error and variance in open loop and the best tracking in closed loop, in real time. Future work will improve robustness to noisier observations while preserving competitive computational cost.
%%%%%%%%%%%%%%%%%%%%%%%%%%%%%%%%%%%%%%%%
\bibliographystyle{IEEEtran}
\bibliography{bibliography}
\end{document}